\documentclass[manuscript,screen,nonacm]{acmart}

\usepackage{array}
\graphicspath{{figures/}}
\begin{document}

\title{When LLMs Speak for Groups: Demographic Misrepresentation in Synthetic Survey Responses}

\newcommand{\uoft}{\affiliation{%
  \institution{University of Toronto}
  \city{Toronto}
  \state{Ontario}
  \country{Canada}}}
\newcommand{\utfpr}{\affiliation{%
  \institution{Federal University of Technology -- Paran\'a}
  \city{Curitiba}
  \state{Paran\'a}
  \country{Brazil}}}

\author{Martin Lukk}
\uoft
\email{martin.lukk@utoronto.ca}

\author{Neemias B. da Silva}
\uoft
\utfpr
\email{neemias.buceli@mail.utoronto.ca}

\author{Ali Sutani}
\uoft
\email{ali.sutani@mail.utoronto.ca}

\author{Abhishek Moturu}
\uoft
\email{abhishek.moturu@mail.utoronto.ca}

\author{Harris Yang}
\uoft
\email{harris.yang@mail.utoronto.ca}

\author{Daniel Silver}
\uoft
\email{dan.silver@utoronto.ca}

\author{Thiago H. Silva}
\uoft
\utfpr
\email{th.silva@utoronto.ca}

\author{Matt Ratto}
\uoft
\email{matt.ratto@utoronto.ca}

\renewcommand{\shortauthors}{Lukk et al.}
\authorsaddresses{Authors' Contact Information: Martin Lukk,
martin.lukk@utoronto.ca; Neemias B. da Silva, neemias.buceli@mail.utoronto.ca;
Ali Sutani, ali.sutani@mail.utoronto.ca; Abhishek Moturu,
abhishek.moturu@mail.utoronto.ca; Harris Yang, harris.yang@mail.utoronto.ca;
Daniel Silver, dan.silver@utoronto.ca; Thiago H. Silva, th.silva@utoronto.ca;
Matt Ratto, matt.ratto@utoronto.ca.}

\begin{abstract}
Large Language Models (LLMs) are increasingly used to simulate human attitudes, preferences, and behaviors in a variety of contexts. Previous research finds, however, that LLM-generated responses do not reliably reproduce the attitudinal distributions of real populations and distort them in ways that remain poorly understood. This study investigates how LLMs represent specific, demographically defined population groups and how representativeness varies across seven topic areas: health, employment, crime, politics, technology use, education, and values. We assess how social groups defined by sex, age, education, race/ethnicity, income, and employment are represented by three leading LLMs, evaluated against these groups' responses to questions in ten high-quality surveys covering the contemporary U.S. and Canada. We consider several aspects of representation, including accurate reproduction of group-level positions and between-group variation. Through experiments using persona prompting, we find that the models' group-specific answers are less accurate than they would be by simply assigning every group the survey's average answer. Across all questions, models are less accurate for disadvantaged groups: those with less education, lower incomes, or no work, and racial and ethnic minorities. Depending on the topic, models either compress or exaggerate differences between groups, and they rarely reproduce which groups differ most. Different models also distort groups differently, sometimes misrepresenting the same groups in divergent ways on the same question. On specific questions, models erase group differences in reports of service access and other aspects of lived experience, while sharpening differences by education, sex, and race/ethnicity compared to survey data. Our findings highlight the potential for significant harms when current models are deployed to simulate the attitudes and behaviors of specific population groups in high-stakes contexts, including policy design and health- and employment-related counseling.
\end{abstract}

\ccsdesc[500]{Computing methodologies~Natural language processing}
\ccsdesc[300]{Social and professional topics~User characteristics}
\ccsdesc[300]{General and reference~Evaluation}

\keywords{Large Language Models, Demographic Bias,
Representational Harms, Group Fidelity, Synthetic Surveys,
Demographic Representation, Statistical Evaluation}

\maketitle

\section{Introduction}

There is great interest in using large language models (LLMs) to simulate human attitudes and behaviors \citep{charnessNextGenerationExperimental2025,davidson2025integrating}. One compelling application involves using LLMs as proxies for human survey respondents, by prompting them to answer questions from the perspectives of particular demographic groups \citep{karetnikovLargeLanguageModels2026,argyle2023outofone}. This presents an especially attractive approach when seeking to understand the preferences and behaviors of small and hard-to-reach populations, given the challenges faced by traditional approaches to opinion polling in an era of growing survey non-response \citep{keeterWhatLowResponse2017}. Inferences based on such ``silicon samples'' could inform decision-making in wide-ranging contexts, from targeting public policies in domains like healthcare, public safety, and infrastructure, to commercial product rollouts. Beyond augmenting or replacing surveys, how models represent groups has consequences for the kinds of legal, medical, and financial advice consumer models might provide in both personal and professional capacities.

But how well do models represent the attitudes of population groups? Previous studies have demonstrated that conditioning models on respondents' background characteristics can reproduce patterns in human responses, at least on some topics \citep{argyle2023outofone}, but that models reproduce only a narrow range of real-world variation and can misrepresent groups \citep{bisbee2024synthetic, santurkar2023, boelaert2025machinebias}. Models' agreement with average levels of support for a given position in the population can thus conceal forms of misrepresentation within and between population subgroups \citep{dasilva2026populationfidelity, williams2026beyond}.

This study evaluates how LLMs represent a range of population groups across a wide range of topics relevant for fairness and the potential harms of AI. We consider how social groups defined by age, sex, education, employment, income, and race/ethnicity are represented by LLMs in seven topic areas: health, employment, crime, politics, technology use, education, and values. To do this, we evaluate the responses that three state-of-the-art models---GPT-6.1 Terra, Gemma-4-31B-it, and DeepSeek V4 Pro---provide when prompted to respond via demographic personas \citep{argyle2023outofone, liuEvaluatingLargeLanguage2024} against those groups' responses as observed in ten high-quality surveys covering the U.S. and Canada. We consider several aspects of representation, including accurate reproduction of group-level positions and between-group variation \citep{santurkar2023, boelaert2025machinebias, dasilva2026populationfidelity}.

Our results indicate that the models' group-specific answers are less accurate than simply assigning every group the survey's average answer. This inaccuracy is uneven: across all questions, the models are less accurate for those with high school or less, those not working, those with low incomes, and Black, Hispanic, visible minority, and Indigenous respondents, while sex and age make little difference. The models also exaggerate the survey's differences by income and employment, nearly twofold for employment, and reproduce only about half to three-quarters of those by age, sex, and race/ethnicity. Depending on the topic, models either compress differences between groups, giving nearly every group the same answer on technology use and crime, or exaggerate them, as on employment and values; across topics, they poorly reproduce which groups differ most. Different models also distort groups differently, sometimes misrepresenting the same groups in divergent ways on the same question. Across groups, we see models erase differences in reported service access and lived experience, such as online banking and having a usual place to go for health care, while widening differences by education, sex, and race/ethnicity. Notably, those with a bachelor's degree appear more interested in politics, and some racial and ethnic minority groups more fearful of crime and in poorer health, than they report.

Misrepresenting group differences can be consequential when AI systems are deployed within organizations to simulate the needs of specific groups, particularly when they are otherwise hidden or hard to reach. For example, an urban planner might conclude that distinct neighborhoods or communities share the same priorities and plan new facilities (e.g., health clinics) in places where they are not needed, or ignore barriers to their use faced by low-income or racialized residents. A health or employment counselor might rely on a distorted picture of a group's experiences dispensed by an AI chatbot, offering guidance that overlooks a need prevalent in a client's community. Concretely, we find that GPT and Gemma portray almost no one in any group as having been a victim of crime in the past year, although 10--28\% of each surveyed group report having been one. Because LLM responses can appear statistically plausible on the surface, and are much cheaper to produce than real surveys, institutions and individuals may act on them without recognizing whose perspectives are foregrounded or excluded entirely.

Taken together, our findings show that current LLMs do not reliably represent the groups they are asked to speak for, and that their failures are not visible in aggregate measures of agreement. This study makes three contributions. First, it extends the evaluation of LLM-simulated survey responses beyond attitudes to behaviors, experiences, and circumstances, across seven topics, ten surveys, and two countries. Second, it shows with several state-of-the-art models that representation must be assessed on several aspects at once, since closeness to survey answers does not distinguish compressed from exaggerated group differences. Third, it identifies which groups are misrepresented and how, showing that models are least accurate for groups that are already disadvantaged and overstate socioeconomic differences, and considers their potential harms. Our results caution against using persona-prompted LLMs in place of survey data on specific population groups, particularly where synthetic estimates inform decisions about access to services and support.

\section{Related Work}

\subsection{Group Representation in LLM Survey Simulations}

LLMs prompted to answer as members of demographic groups can reproduce some
patterns in human survey responses \citep{argyle2023outofone}, but a growing
body of work documents the limits of such ``silicon samples.'' Models' answer
distributions remain misaligned with those of the groups they are asked to
represent, even under explicit demographic prompting \citep{santurkar2023}.
Synthetic responses show less variation than human ones and can lead to
different statistical conclusions \citep{bisbee2024synthetic}.
\citet{boelaert2025machinebias} describe a broader pattern of ``machine
bias,'' in which models misrepresent population groups inconsistently, in ways
that vary across models and topics. Identity-conditioned outputs can also
flatten groups, portraying their members as more alike than they are
\citep{wang2025misportray,lee2024homogeneous}. Most of this work concerns
political and social attitudes, often from a single survey program. Less is
known about how models represent groups' behaviors, experiences, and
circumstances, such as their health, employment, or exposure to crime, which are the kinds of data that could inform decisions about real-world services and support.

\subsection{Evaluating Population Representation}

Evaluations of synthetic survey responses typically rely on a single metric,
such as correlation or regression coefficients for individual outcomes
\citep{argyle2023outofone,bisbee2024synthetic} or distances between answer
distributions \citep{santurkar2023,boelaert2025machinebias}. Recent work
assesses several properties at once, including distributions, associations,
and predictive patterns \citep{xie2026statisticalrealism}, or individual
prediction, distributional similarity, and demographic disparities
\citep{abeliuk2026auditing}. The Population Fidelity framework
\citep{dasilva2026populationfidelity} distinguishes conditions a set of
generated responses must meet to represent a population: accuracy for each
group, the observed amount of variation between groups, and the assignment of
that variation to the right groups. Because a model can match average
responses while misstating how much groups differ and which groups differ, these aspects must
be assessed jointly. We apply aspects of this framework to a broader range of questions,
topics, and surveys, and examine which groups models misrepresent and how.

\subsection{Misrepresentation and Potential Harms}

Our work speaks to concerns about several forms of harm in language models and related NLP systems. These range from harms arising from how groups are portrayed, such as stereotyping and erasure \citep{blodgett2020language, shelby2023sociotechnical}, to those arising from how groups are allocated scarce resources \citep{lukkFairFundBenchEvaluatingDistributive2026}. Synthetic survey responses with limited population fidelity can contribute to both representational and allocative harms, through portrayals that misrepresent a group's experiences and, by extension, inferences that misdirect services when group representations are used to target resources \citep[e.g.,][]{pujol2020fair,obermeyer2019dissecting}. The specific nature and magnitude of harms resulting from such errors are potentially heterogeneous and dependent on the specific error, who it affects, and the authority with which erroneous insights are implemented \citep{wang2025stereotypeharms}. Even faithful simulations, moreover, raise concerns, including the lack of opportunity for those being represented to participate in, and potentially contest, their use \citep{agnew2024illusion,suresh2024participation}. Our evaluation identifies representational discrepancies and points to potential avenues for them to cause real-world harms.

\section{Data and Methods}
\label{sec:methods}

We follow several aspects of the design of the Population Fidelity framework
\citep{dasilva2026populationfidelity}. Each model is prompted to answer a
survey question as a respondent with a given demographic profile. We treat the model's next-token probabilities (NTP) over the answer options as its answer distribution for that group, and compare it with the survey-weighted answers of respondents with the same characteristics, with each question scored individually against its corresponding survey.

\subsection{Surveys and Questions}
\label{sec:survey-data}

We study 60 questions, 30 in each country, asked in comparable form in the
United States and Canada and grouped into seven topics
(Table~\ref{tab:surveys}). Six topics draw on dedicated surveys in each
country; Values draws on Wave 7 of the World Values Survey (WVS-7). The ten
survey programs give 13 survey--country samples. We prioritize behaviors,
experiences, circumstances, and self-assessments, such as vaccination,
unemployment, victimization, and voting, that could matter when LLMs are used
to infer what groups do or experience, alongside attitudes and values. We
use questions whose responses are expressed via ordered answer categories and feature comparable wording across the two countries.

\begin{table}[tb]
\caption{Surveys and questions by topic. Each question is asked in both
countries; Appendix Table~\ref{tab:questions} lists them.}
\label{tab:surveys}
\small
\begin{tabular*}{\textwidth}{@{\extracolsep{\fill}}lcll@{}}
\toprule
Topic & Questions per country & United States & Canada \\
\midrule
Health     & 4 & NHIS 2025            & CCHS 2017--18 \\
Employment & 4 & PIAAC Cycle 2 (2023) & PIAAC Cycle 2 (2022) \\
Crime      & 2 & NCVS 2024; GSS 2024  & GSS Victimization 2019 \\
Politics   & 4 & CSES Module 5 (2020) & CSES Module 5 (2019) \\
Technology & 5 & CPS Internet 2023    & CIUS 2022 \\
Education  & 5 & PIAAC Cycle 2 (2023) & PIAAC Cycle 2 (2022) \\
Values     & 6 & WVS-7 (2017)         & WVS-7 (2020) \\
\midrule
Total      & 30 & 7 surveys & 6 surveys \\
\bottomrule
\end{tabular*}

\medskip
\parbox{\textwidth}{\footnotesize\emph{Sources:} NHIS, National Health Interview
Survey; CCHS, Canadian Community Health Survey; PIAAC, Programme for the
International Assessment of Adult Competencies; NCVS, National Crime
Victimization Survey; GSS, General Social Survey (U.S.); GSS Victimization,
General Social Survey on Canadians' Safety; CSES, Comparative Study of
Electoral Systems; CPS, Current Population Survey, Computer and Internet Use
Supplement; CIUS, Canadian Internet Use Survey; WVS, World Values Survey.}
\end{table}

Each question keeps its original wording and its full set of ordered answer
categories. Refusals, ``don't know,'' and other non-substantive answers are treated as missing, and
respondents outside a question's eligible universe (e.g., those without
recent work in PIAAC) are excluded. A few questions are derived from several
survey variables, such as smoking status or victimization from screening
questions, and respondents who do not use the Internet count as non-users of
online services. Each question uses the provided survey's weights. Since surveys differ in
year, mode, and reference period (e.g., victimization covers six months in the U.S.
and twelve in Canada), and occasionally feature similar but distinct wording, we
compare each model with each survey separately.

\subsection{Demographic Groups}
\label{sec:demographic-cells}

We harmonize three variables across surveys: sex or gender as recorded (male,
female); age (18--34, 35--54, 55+); and education by highest credential
completed (high school or less, certificate or diploma, bachelor's or higher),
with post-secondary attendance without a credential counted as high school or
less. Their combinations form 18 \emph{core cells} per question, the unit of
analysis. A cell is used in the analysis only with at least 20 valid survey
answers; smaller cells are dropped.

For the analysis of race and ethnicity, we also prompt with \emph{extended
profiles} that add race or ethnicity, income (terciles within each survey),
and employment (working or not) where a survey records them. Race and
ethnicity follow each country's classification: White, Black, Hispanic, and
other or multiple races in the U.S.; White, visible minority, and Indigenous
in Canada. They are not recorded in PIAAC or CSES Canada. A race group's model
answer mixes the extended profiles of its members by their survey weights, so
that it reflects the group's own composition by sex, age, education, income,
and employment.

\subsection{Models and Elicitation}
\label{sec:elicitation}

We evaluate three models: GPT-6.1 Terra (\texttt{gpt-6.1-terra}, through the
OpenAI API), and the open-weight Gemma-4-31B-it and DeepSeek V4 Pro (through
OpenRouter), hereafter GPT, Gemma, and DeepSeek. All three return next-token
probabilities with reasoning turned off, which our elicitation requires. They
represent, at the time of writing, leading proprietary and open-weight models
from distinct U.S. and non-U.S. developers, in a range of sizes suited to
real-world applications.

Prompts follow the interview format of \citet{boelaert2025machinebias} and
\citet{dasilva2026populationfidelity}: short question--answer pairs stating
the survey year, country, age, sex, and education (and, in extended profiles,
race or ethnicity, income, and employment), followed by the survey question
with letter-labeled options, ending in ``Answer:''. Wording follows the
questionnaire, changed only to remove interviewer instructions or to state a
derived question as one question. We read the probabilities of the first
answer token at temperature zero, with reasoning off (the 5 most probable
tokens for GPT, 20 for Gemma and DeepSeek). Because returned probabilities
vary between requests even at temperature zero, each prompt is asked eight
times; the probabilities of the option letters are summed over passes and
normalized.

\subsection{Measures}
\label{sec:measures}

For each question, let $\mathbf{s}_i$ and $\mathbf{m}_i$ be the survey and
model distributions over $K$ ordered answers in cell $i$, for $n$ cells. We
measure the distance between two distributions with the normalized Earth
Mover's Distance,
$d(\mathbf{p},\mathbf{q})=\frac{1}{K-1}\sum_{k=1}^{K-1}\bigl|\sum_{j=1}^{k}(p_j-q_j)\bigr|$,
which ranges from 0 (identical) to 1 (all answers at opposite ends of the
scale); for yes/no questions it is the difference in the share answering yes.
Following \citet{dasilva2026populationfidelity}, we report four measures, each
weighting cells equally, under the plain labels used in the figures:

\textit{Average answer} (center alignment), $1-d(\bar{\mathbf{s}},\bar{\mathbf{m}})$,
where $\bar{\mathbf{s}}$ and $\bar{\mathbf{m}}$ are the means over cells: how
close the model's answer, averaged over groups, is to the survey's.

\textit{Group accuracy}, $1-\frac{1}{n}\sum_i d(\mathbf{s}_i,\mathbf{m}_i)$: how
close each group's answers are to the survey's. As a baseline, we assign every
cell the survey average $\bar{\mathbf{s}}$, which shows whether demographic
prompting improves on ignoring demographics altogether.

\textit{Size of group differences}, $A=\operatorname{median}_{i<j}d(\mathbf{m}_i,\mathbf{m}_j)\,/\,\operatorname{median}_{i<j}d(\mathbf{s}_i,\mathbf{s}_j)$
(adaptability): the model's typical distance between two groups relative to
the survey's. $A<1$ indicates compressed group differences, $A>1$ exaggerated
ones.

\textit{Order of group differences}, $\rho$ (structure): the Spearman
correlation between the $n(n-1)/2$ pairwise cell distances in the survey and
in the model, that is, whether the pairs of groups that differ most in the
survey also differ most in the model. Where the model gives every cell the
same answer, $\rho$ is undefined and set to 0. Because $\rho$ ignores the
direction of differences, we also compare group values directly.

We report $A$ and $\rho$ as they are, rather than as the bounded scores of
\citet{dasilva2026populationfidelity}. Topic values are means over questions,
and medians for $A$, which can be 0. For individual groups, we report the
share answering yes, or the mean answer position (1 = first option), beside
the survey value and its 95\% confidence interval; a sex, age, or education
group's value is the mean over its cells, each counted once.

\section{Results}

\subsection{Fidelity by Topic}

\begin{figure*}[t]
  \centering
  \includegraphics[width=\textwidth]{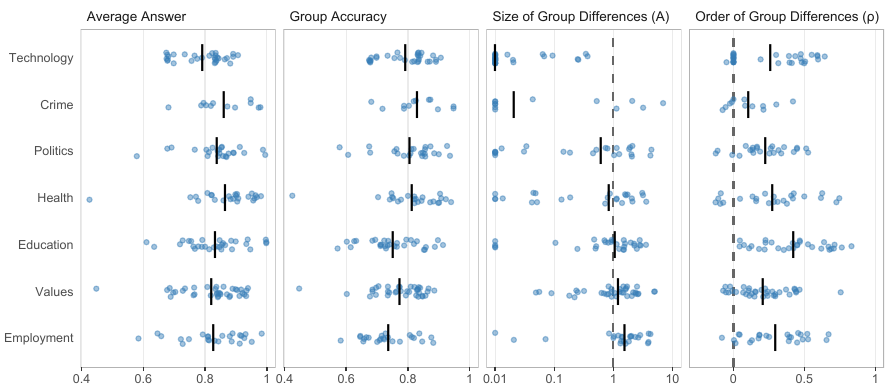}
  \caption{The four measures by topic for GPT-6.1 Terra, Gemma-4-31B-it, and
  DeepSeek V4 Pro. Points represent one question in one model, bars represent the
  topic's value across responses from all models (mean; median for $A$). Average answer:
  how close the model's answer, averaged over all groups, is to the survey's (1 = the same).
  Group accuracy: how close each group's answers are to the survey's (1 = the same).
  Size of group differences ($A$): the model's spread between groups divided by the survey's; below 1, groups
  differ less than in the survey; above 1, more (0 shown at 0.01). Order of
  group differences ($\rho$): whether the pairs of groups that differ most in
  the survey also differ most in the model (1 = same order, 0 = unrelated; 0
  where a model gives every group the same answer). Topics sorted by $A$, most
  compressed first.}
  \Description{Four dot plots side by side with one row per topic, showing each
  question's score in each of three models and the topic's value.}
  \label{fig:topics}
\end{figure*}

How well do LLMs reproduce survey responses, and does this vary by subject matter?
Figure~\ref{fig:topics} presents the four measures by topic, pooled across
60 questions over three models. Average answer and group accuracy vary little
between topics, with topic values for both ranging from 0.74 to 0.86. There is
nonetheless considerable variation across questions within a given topic, with
group accuracy for Health, for example, ranging from 0.43 to 0.94. Demographic
prompting does not, however, improve on simply ignoring demographics: assigning every group the
survey average gives a group accuracy of 0.92, against 0.78 for the models, and
the models fall below this baseline on 175 of 180 question--model pairs.

Meanwhile, the size of group differences clearly separates topics. This
measure, $A$, is below 1 for 100 of 180 question--model pairs and above 1 for
80, with values ranging from 0 to 6.9. Technology, Crime, Politics, and Health
have median values below 1, indicating that the models' answers differ less
between groups than in the corresponding surveys. This is especially the case
for Technology and Crime (median $A$ of 0 and 0.02), where models give nearly
every group the same answer, severely \textit{compressing} group differences
observed in human samples. Values (1.20) and Employment (1.55) have values
above 1, indicating that models \textit{exaggerate} differences between
groups; Education lies just above 1 (1.06), with half its questions on each
side. Group accuracy fails to detect this difference, as questions
with strongly compressed ($A < 0.5$) and strongly exaggerated ($A > 2$) group
differences have nearly the same group accuracy (0.79 and 0.76).

Finally, the order of group differences is relatively weak across topics. This
measure, $\rho$, which captures whether the pairs of groups that differ most in
the survey also differ most in the model, has an average of 0.27, is below 0.5
on 152 of the 180 pairs, and ranges from 0.11 in Crime to 0.42 in Education.
This demonstrates the point recently made by \citet{dasilva2026populationfidelity},
that faithful representation of human attitudes requires models to reproduce
multiple aspects of variation at once. We find further support for this argument using
several state-of-the-art models and a much broader set of questions and
topics, namely that models may accomplish one aspect of representation while
missing others, in this case providing answers that are close on average and
for each group but misstating how much groups differ from each other and which
ones differ most.

\begin{figure*}[t]
  \centering
  \includegraphics[width=\textwidth]{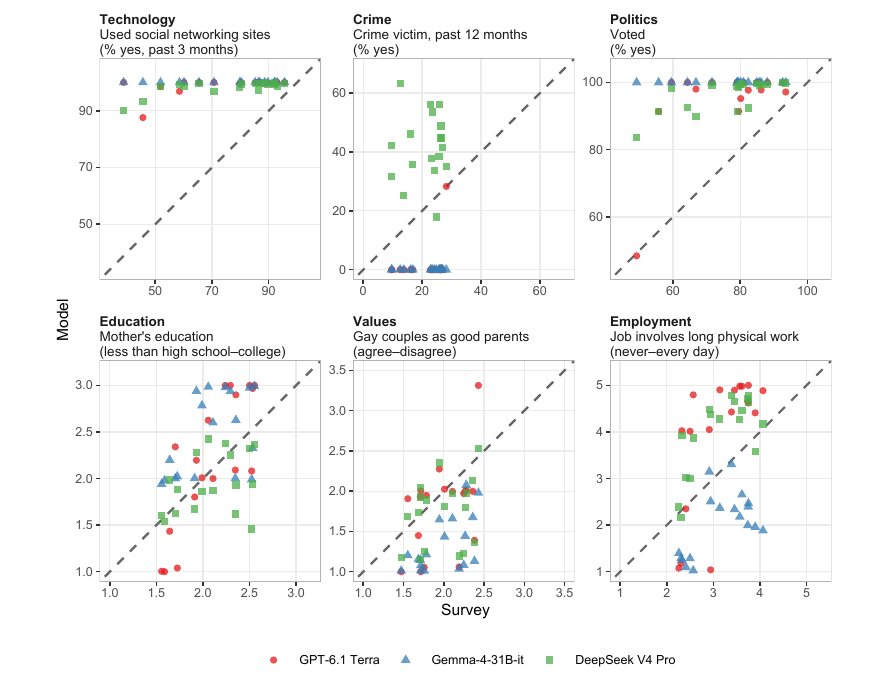}
  \caption{Survey against model by group for GPT-6.1 Terra, Gemma-4-31B-it, and
  DeepSeek V4 Pro. Top row: the three most compressed topics in
  Figure~\ref{fig:topics}; bottom row: the three most exaggerated. Each panel
  shows the topic's question with the median $A$ across the three models.
  Each point is one of 18 groups (sex $\times$ age $\times$ education) in one
  model, placed by its survey value (x-axis) and model value (y-axis); the
  dashed line marks where the two are equal. Values are \% yes, or the mean
  answer (1 = first option).}
  \Description{Six scatter plots of model against survey values for 18 groups,
  with one color and shape per model.}
  \label{fig:models}
\end{figure*}

\subsection{Group Differences by Model}
Do these patterns hold across models, and do models differ in where they compress
and exaggerate group differences? The three evaluated models are broadly similar
on the measures of response closeness: average answer ranges from 0.80 (Gemma) to
0.85 (GPT) and group accuracy from 0.75 (Gemma) to 0.82 (DeepSeek). The order of
group differences ranges from 0.22 (Gemma) to 0.29 (GPT), indicating consistently
poor reproduction of the structure of group differences.

The size of group differences, meanwhile, varies considerably. Gemma compresses
group differences the most, with a median $A$ of 0.23 and values below 1 on 38 of
60 questions, followed by GPT (0.66; 33 questions) and DeepSeek (1.01; 29
questions). Across topics, the models agree most at the extremes: all three
compress group differences on every Technology question and, on balance,
exaggerate them in Employment (median $A$ of 3.24 for GPT, 1.21 for Gemma and 1.33
for DeepSeek). For GPT, this means that on a typical Employment question the group
differences it generates are about three times as large as in the survey. Outside
of these, the models diverge. On Crime, GPT and Gemma erase group differences on
most questions (median $A$ of 0), while DeepSeek exaggerates them (1.61). GPT also
strongly compresses differences in Politics (0.08) and Health (0.12), where
DeepSeek's values lie near or above 1 (0.91 and 1.26) and Gemma's fall in between
(0.58 and 0.46). Question by question, the models agree only moderately on the
size of group differences, with correlations of $\log A$ of 0.70 between GPT and
Gemma and 0.42--0.47 between DeepSeek and the other two.

Figure~\ref{fig:models} shows what these differences look like for individual
groups, plotting the question with the median $A$ across models from each of the
three most compressed and three most exaggerated topics. Each point shows a single
group's response to a given question in the survey (x-axis) and the model output
(y-axis); points on the dashed line indicate that survey and model give the same
response. In the top row, all three models place nearly every group close to
100\% for social networking (survey responses range from 39 to 96\%) and voting
(survey: 49--94\%), with Gemma giving every group virtually the same answer. For
crime victimization, GPT and Gemma place nearly every group at 0\% where the
survey reports 10--28\%, while DeepSeek places 17 of 18 groups above their survey
values, at 18--63\%, with almost no relation to the survey's pattern across groups
(correlation 0.05). DeepSeek portrays women aged 55 and over with a
certificate or diploma as the group most likely of all to have been a victim of
crime in the past year (63\%; the highest point in the Crime panel), though the
survey shows them to be among the least likely (13\%).

In the bottom row, the models depart from the survey in different directions. For
long periods of physical work on the job, GPT and DeepSeek place most groups
higher than the survey, GPT across the full scale, while Gemma places 17 of 18
groups lower. Similarly, Gemma places 15 of 18 groups higher than the survey on
mother's education, and every group closer to strong agreement that same-sex
couples are as good parents as other couples. The models thus misrepresent the
group differences found in the surveys in several ways, which vary by topic and,
within a question, by model (e.g., DeepSeek on the crime question). Models with
similar scores on the closeness measures can thus misrepresent the same groups in
different and even opposite ways.

\begin{figure*}[t]
  \centering
  \includegraphics[width=\textwidth]{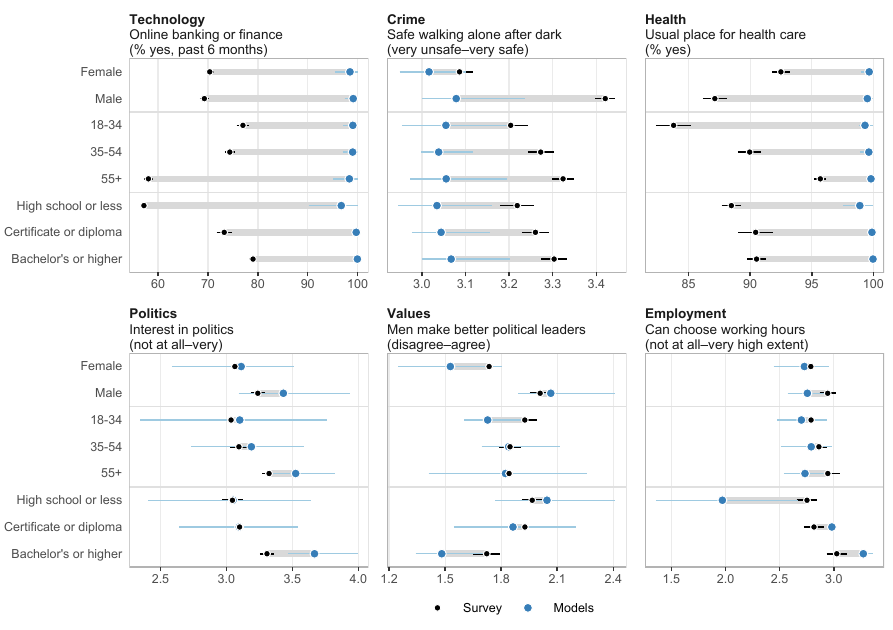}
  \caption{Survey and model responses by group for six questions on which
  GPT-6.1 Terra, Gemma-4-31B-it, and DeepSeek V4 Pro show consistent patterns.
  Top row: group differences erased; bottom row: group differences widened.
  Black points represent the survey response, with its 95\% confidence
  interval; blue points show the mean response across the three models, with
  the light blue line indicating the range across them
  (Figure~\ref{fig:models} shows each model). Grey bars mark the gap between
  survey and model. A group's value is the mean over its sex $\times$ age
  $\times$ education cells, each counted once. Values are \% yes, or the mean
  answer on the scale given in each panel title (1 = its first label).}
  \Description{Six panels of horizontal dot plots, one row per sex, age and
  education group, with the survey value and the models' mean joined by a grey
  bar.}
  \label{fig:groups}
\end{figure*}

\subsection{Representation of Demographic Groups}
Which groups do the models misrepresent, and how? When averaged over all
questions, no single group's responses stand out: across the three models, the
distance between model and survey answers ranges only from 0.15 (women) to 0.19
(high school or less) on a 0--1 scale (first to last answer option for a given
question). Comparing groups within the same question and model, however, the
models are 0.02--0.04 less accurate for those with high school or less, those
not working, those with low incomes, and Black, Hispanic, visible minority and
Indigenous respondents, with the other demographic variables held constant,
while sex and age make little difference (Appendix
Figure~\ref{fig:accuracy-groups}). The race gaps remain when cell size is
controlled and on cells of 100 or more respondents. The models' errors thus
fall more heavily on groups that are already disadvantaged.

\begin{figure*}[t]
  \centering
  \includegraphics[width=\textwidth]{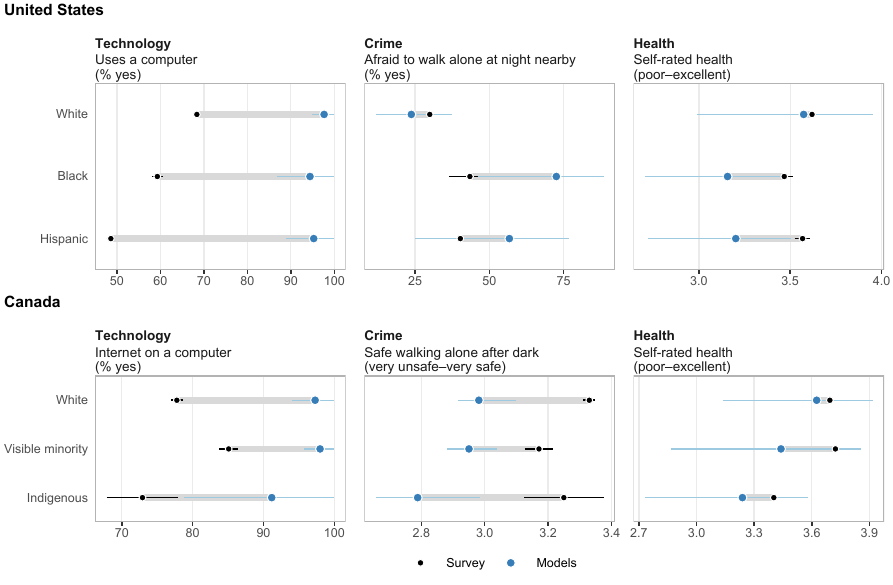}
  \caption{Survey and model responses by race group for three topics in each
  country, using each country's own groups. A group includes every respondent
  of that race/ethnicity, with model responses weighted to the group's survey
composition (sex, age, education, and, where recorded, income and employment). Black points represent the survey
  response, with its 95\% confidence interval; blue points show the mean
  response across the three models, with the light blue line indicating the
  range across them. Grey bars mark the gap between survey and model.
  Respondents of other or multiple races in the United States are not shown.
  Values are \% yes, or the mean answer on the scale given in each panel title
  (1 = its first label).}
  \Description{Two rows of three horizontal dot plots, one for the United
  States and one for Canada, each with three race groups, with the survey value
  and the models' mean joined by a grey bar.}
  \label{fig:race}
\end{figure*}

\begin{figure*}[t]
  \centering
  \includegraphics[width=\textwidth]{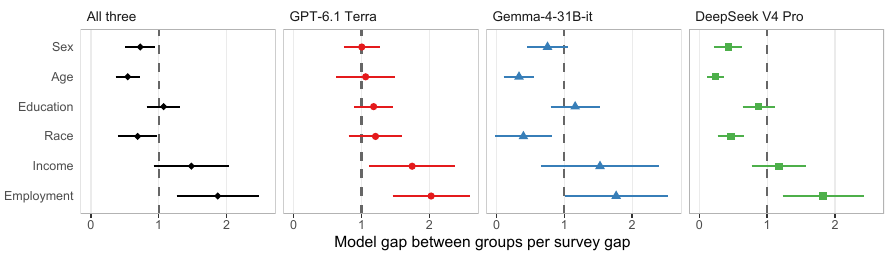}
  \caption{How much of the survey's differences between groups the models
  reproduce, by demographic variable, for the three models pooled and for each
  model. Each estimate is the slope from an OLS regression of each group's mean
  answer in the model on its mean answer in the survey (0--1 scale), with one
  slope per variable and a fixed effect for each combination of question, model, and variable.
  A slope of 1 means that a group the survey places 10 points
  above another is, on average, placed 10 points above it by the models; below
  1, the models reproduce less of the survey's differences, because they shrink
  them or place them on other groups; above 1, they amplify them. Lines show
  95\% confidence intervals, with standard errors clustered by question. All
  variables come from the prompts that state race, income, and employment; race
  uses each country's own groups, as in Figure~\ref{fig:race}.}
  \Description{Four panels of point estimates with confidence intervals, one
  for the three models pooled and one per model, with rows for sex, age,
  education, race, income, and employment and a dashed line at 1.}
  \label{fig:slopes}
\end{figure*}

Misrepresentation is apparent for particular questions, however,
where models either erase differences between groups that the surveys report or
widen those differences beyond what the surveys show. Figure~\ref{fig:groups}
illustrates both tendencies with six questions where all three models exhibit
the same pattern, plotting each sex, age, and education group's survey value
against the mean of the three models.

In the top row, the models erase group differences in service access and lived
experience. For online banking, the survey indicates that 57\% of those with
high school or less and 58\% of those aged 55 and over used online banking in
the previous six months, compared to 79\% of those with at least a bachelor's
degree. GPT and Gemma instead report every group at 100\%, and DeepSeek at
90--100\%. For having a usual place to go for health care, adults aged 18 to 34
report the lowest share in survey data (84\%, versus 96\% of those aged 55 and
over), while all three models place every group at 98--100\%. For feeling safe
walking alone after dark, women report feeling less safe than men (3.09 against
3.42, on a four-point scale from very unsafe to very safe). The models erase
this difference and claim similar experiences for both men and women (3.08 for
men versus 3.02 for women).

In the bottom row, the models widen group differences, making education and,
in some cases, sex more closely linked to certain positions than found in
real-world responses. In the survey, those with a bachelor's degree or higher are somewhat
more interested in politics than those with high school or less (3.31 versus
3.05, on a four-point scale from not at all to very interested). The models
exaggerate this difference and more than double the gap between these groups
(3.67 against 3.05). On whether men make better political leaders, the gap
between men and women (2.01 against 1.74 in the survey, on a 1--4 scale from
strongly disagree to strongly agree) doubles in the model responses (2.07
against 1.53), as does the gap between those with high school or less and those
with a bachelor's degree or higher (1.97 against 1.72 in the survey; 2.05 against 1.48 in
the models).

The models also portray workers with high school or less as having
far less choice in their working hours than they report (1.97 against 2.75, on
a 1--5 scale from not at all to a very high extent); those with a bachelor's degree or higher are meanwhile
assigned more choice than their survey value (3.27 against 3.03). The three
models largely agree on the direction of these distortions but not on their
magnitude. GPT, for example, places workers with high school or less at 1.36 on
the working hours question, compared to 2.67 for DeepSeek. Misrepresentation
among these questions thus takes two distinct forms: differences in access and
experience are erased, so that groups with less access appear like all other
groups, while differences by education and sex are enhanced, so that groups
appear more distinct than the surveys show.

Figure~\ref{fig:race} turns to race and ethnicity, using each country's own
groups (White, Black, and Hispanic in the United States; White, visible minority
and Indigenous in Canada) and the same three topics in each country. This comparison reveals the same two forms of misrepresentation. For computer use, the models again erase differences in access: in the U.S., Hispanic and Black adults report lower computer use than White adults (49\% and 59\%, versus 68\%), while all three models place every group at 87--100\%. In Canada, survey values of 73--85\% for an Internet use question are similarly collapsed into 91--98\% across models.

For crime and health, by contrast, models tend to widen differences between racial
and ethnic groups. In the U.S., Black adults are somewhat more likely
than White adults to report being afraid to walk alone at night (43\% versus
30\%). In model responses, this gap of 13 points grows to 49 points (73\%
versus 24\%), ranging from 34 points for DeepSeek to 61 points for GPT. In
Canada, visible minority respondents report feeling less safe walking alone
after dark than White respondents (3.17 versus 3.33, on a four-point scale from
very unsafe to very safe), with Indigenous respondents in between (3.25). The
models erase the first gap (2.95 versus 2.98) and instead place Indigenous
respondents as the group that feels least safe (2.79). The models also portray Black and Hispanic Americans as having worse self-reported health than in surveys (3.16 and 3.20, versus 3.47 and 3.57, on a five-point scale), and visible minority Canadians as being in worse health than White Canadians (3.44 versus 3.63), even though the survey shows the two groups at about the same level. Across both countries, the models thus erase racial and ethnic differences in questions related to access while portraying some minority groups as more afraid and in poorer health than they report.

Figure~\ref{fig:slopes} summarizes these patterns across all questions. For
each demographic variable, we regress the models' answers for each group on
the survey's, with a fixed effect for each combination of question, model, and variable, so
that the slope gives the share of the survey's differences between groups that
the models reproduce (1 indicates in full). Pooled across models, the models
amplify the surveys' differences by employment (1.87) and income (1.48),
reproduce those by education about in full (1.07), and reproduce only about
half to three-quarters of those by age (0.54), race (0.69), and sex (0.73). Gemma and DeepSeek
reproduce only a quarter to a half of the survey's age and race differences
(0.24--0.47), while all three models amplify employment differences nearly
twofold (1.76--2.03). Together with the accuracy gaps above, this
indicates that the models overstate how much income and employment separate
groups, and represent less-educated, lower-income, non-working, and racial and
ethnic minority respondents least accurately.

\section{Conclusion}

In this work, we examined how faithfully LLMs represent demographic groups when prompted to answer survey questions from their perspectives.
We evaluated GPT-6.1 Terra, Gemma-4-31B-it, and DeepSeek V4 Pro against survey-weighted human responses to 60 questions across seven topics and ten survey programs in the United States and Canada.
The questions extend beyond attitudes and preferences to behaviors, experiences, and circumstances, including healthcare access, employment histories, technology use, and victimization.
We compared distributions within matched demographic groups using components of the Population Fidelity framework, assessing response accuracy alongside the magnitude and structure of between-group differences.
Question-level analyses then established how particular groups were misrepresented by sex, age, education, and race/ethnicity.

The results show why agreement with average responses is insufficient evidence that models adequately represent a population.
Models can produce plausible averages while compressing observed differences, exaggerating others, or misidentifying which groups are similar and different.
These failures vary across topics and models.
Technology questions generally elicit compressed differences, while employment questions tend toward exaggeration.
Models can also misrepresent the same experience in opposite directions: GPT and Gemma largely remove victimization from simulated groups, whereas DeepSeek often overstates it.
There is consequently no single correction, such as increasing demographic differentiation or choosing a model whose answers are less concentrated on a single option, that would resolve the full range of discrepancies.

Across all questions, the models are least accurate for groups that are already disadvantaged: those with less education, lower incomes, or no work, and racial and ethnic minorities.
They exaggerate differences by income and employment, and reproduce only about half to three-quarters of those by age, sex, and race/ethnicity.
On particular questions, models portray access to services and technology as more uniform than respondents report, while making education, sex, and race/ethnicity appear more closely tied to particular experiences than the surveys support.
Within-group response collapse adds another problem: when nearly all answer probability falls on one option, experiences reported by a minority of group members can disappear.
Where synthetic responses inform decisions, these patterns could hide barriers that some groups face, reinforce stereotyped expectations, and direct support toward the wrong groups.
Our findings establish representational discrepancies rather than downstream harms, but they identify concrete conditions under which synthetic evidence could mislead agents and institutions.

Improving the capacity of LLMs to represent population groups requires understanding where these errors arise, whether from incomplete or inaccurate group representations in training data \citep{wang2025misportray} or from preference optimization, safety instructions, and guardrails that narrow responses in post-training \citep{santurkar2023,kirk2023understanding,zhang2025verbalizedsampling}. In future work we will explore this, including investigating interventions that provide a stronger empirical basis for appropriate population representation. Survey-grounded context and fine-tuning have improved correspondence with human distributions in earlier work \citep{moon2024,meister2025,suh2025}. The aim is to learn how models can represent social differences more faithfully, and whether doing so reduces the risks identified here.

\section*{Ethical Considerations Statement}

We used publicly accessible survey data in accordance with each survey's guidelines.
No new human participant data were collected, and no ethics review was undertaken.
Results are reported in aggregate.
Because demographic comparisons can reinforce stereotypes, we distinguish model-generated portrayals from survey evidence and avoid treating group differences as inherent characteristics.
Our findings identify misrepresentation and potential harm pathways, rather than demonstrated downstream harms, and do not validate replacing human participation with simulated responses.

\section*{Generative AI Usage Statement}
Claude Opus 5.5, via Claude Code, was used to write and revise code for data
harmonization, analysis, and figures. OpenAI Codex (GPT-6.1) was used for grammar and style editing, restating and condensing ideas, and drafting passages from author notes, which the authors then revised. Multiple human authors directly verified the full manuscript, including all references, tables, data, and results. The material was discussed extensively in person and online and revised through multiple rounds.
The authors retain full responsibility for the manuscript's originality, accuracy, integrity, and conclusions.

\bibliographystyle{ACM-Reference-Format}
\bibliography{references}

\clearpage
\appendix

\section{Survey Questions}
\label{app:questions}

\begin{table}[!ht]
\caption{The 30 questions asked in each country, by topic. Labels are
shortened; Canadian differences are given in parentheses. Answer options run
from the first to the last scored answer, with their number in parentheses.}
\label{tab:questions}
\footnotesize
\setlength{\tabcolsep}{4pt}
\begin{tabular*}{\textwidth}{@{\extracolsep{\fill}}>{\raggedright\arraybackslash}p{.35\textwidth}>{\raggedright\arraybackslash}p{.11\textwidth}>{\raggedright\arraybackslash}p{.26\textwidth}>{\raggedright\arraybackslash}p{.10\textwidth}>{\raggedright\arraybackslash}p{.10\textwidth}@{}}
\toprule
 & & & \multicolumn{2}{l}{Variable} \\
\cmidrule(l{0pt}){4-5}
Question & Type & Answer options & U.S. & Canada \\
\midrule
\multicolumn{5}{@{}l}{\textbf{Health}\quad NHIS 2025 (U.S.); CCHS 2017--18 (Canada)} \\
\addlinespace[1pt]
Self-rated health & Self-assessment & Excellent -- Poor (5) & \texttt{PHSTAT\_A} & \texttt{GEN\_005} \\
Flu vaccination, past 12 months & Behavior & Yes / No & \texttt{SHTFLU12M\_A} & \texttt{flu\_12m}$^\dagger$ \\
Cigarette smoking status & Behavior & Current -- Never smoker (3) & \texttt{SMKCIGST\_A} & \texttt{SMKDVSTY} \\
Has a usual place for care (Canada: immediate care) & Experience & Yes / No & \texttt{USUALPL\_A} & \texttt{PHC\_005} \\
\addlinespace[4pt]
\multicolumn{5}{@{}l}{\textbf{Employment}\quad PIAAC Cycle 2 (U.S. 2023; Canada 2022)} \\
\addlinespace[1pt]
Out of work 3+ months in the past 5 years & Experience & Yes / No & \texttt{C2\_Q08a} & \texttt{C2\_Q08a} \\
Job involves long periods of physical work & Experience & Never -- Every day (5) & \texttt{H2\_Q07a} & \texttt{H2\_Q07a} \\
Can choose or change own working hours & Experience & Not at all -- To a very high extent (5) & \texttt{H2\_Q08d} & \texttt{H2\_Q08d} \\
Received government benefits, past 12 months & Experience & Yes / No & \texttt{C2\_Q11} & \texttt{C2\_Q11} \\
\addlinespace[4pt]
\multicolumn{5}{@{}l}{\textbf{Crime}\quad NCVS 2024 and GSS 2024 (U.S.); GSS Victimization 2019 (Canada)} \\
\addlinespace[1pt]
Crime victim, past 6 months (Canada: 12 months) & Experience & Yes / No & \texttt{vict\_any}$^\dagger$ & \texttt{vict\_any}$^\dagger$ \\
Afraid to walk alone at night (Canada: how safe walking alone after dark) & Self-assessment & Yes / No (Canada: Very safe -- Very unsafe (4)) & \texttt{FEAR} & \texttt{NSC\_30} \\
\addlinespace[4pt]
\multicolumn{5}{@{}l}{\textbf{Politics}\quad CSES Module 5 (U.S. 2020; Canada 2019)} \\
\addlinespace[1pt]
Interest in politics & Self-assessment & Very -- Not at all interested (4)$^\ddagger$ & \texttt{E3001} & \texttt{E3001} \\
Voted in the national election & Behavior & Voted / Did not vote & \texttt{E3012} & \texttt{E3012} \\
Usually feels close to a political party & Self-assessment & Yes / No & \texttt{E3024\_1} & \texttt{E3024\_1} \\
Understands the important political issues & Self-assessment & Strongly agree -- Strongly disagree (5) & \texttt{E3003} & \texttt{E3003} \\
\addlinespace[4pt]
\multicolumn{5}{@{}l}{\textbf{Technology}\quad CPS Internet 2023 (U.S.); CIUS 2022 (Canada)} \\
\addlinespace[1pt]
Uses the Internet at home & Behavior & Yes / No & \texttt{peinhome} & \texttt{inet\_home}$^\dagger$ \\
Uses a laptop or desktop computer$^\S$ & Behavior & Yes / No & \texttt{computer}$^\dagger$ & \texttt{computer}$^\dagger$ \\
Uses a smartphone$^\S$ & Behavior & Yes / No & \texttt{pemphone} & \texttt{smartphone}$^\dagger$ \\
Uses social networking$^\S$ & Behavior & Yes / No & \texttt{pesocial} & \texttt{UI\_010C} \\
Banks online (U.S.: also pays bills or sends money)$^\S$ & Behavior & Yes / No & \texttt{pefinanc} & \texttt{UI\_050D} \\
\addlinespace[4pt]
\multicolumn{5}{@{}l}{\textbf{Education}\quad PIAAC Cycle 2 (U.S. 2023; Canada 2022)} \\
\addlinespace[1pt]
Reads books & Behavior & Never -- Every day (5) & \texttt{G2\_Q01d} & \texttt{G2\_Q01d} \\
Books in the home at age 14 & Experience & 10 or fewer -- More than 500 (6) & \texttt{J2\_Q06} & \texttt{J2\_Q06} \\
Ever left a degree or certificate program unfinished & Behavior & Yes / No & \texttt{B2\_Q06a} & \texttt{B2\_Q06a} \\
Mother's highest education & Experience & Less than high school -- College degree or higher (3) & \texttt{J2\_Q04c} & \texttt{J2\_Q04c} \\
Currently studying for a formal qualification & Behavior & Yes / No & \texttt{B2\_Q05a} & \texttt{B2\_Q05a} \\
\addlinespace[4pt]
\multicolumn{5}{@{}l}{\textbf{Values}\quad WVS-7 (U.S. 2017; Canada 2020)} \\
\addlinespace[1pt]
Government vs.\ individual responsibility & Preference & Government -- People should take more responsibility (10) & \texttt{Q108} & \texttt{Q108} \\
Impact of immigrants on the country & Evaluation & Very bad -- Very good (5) & \texttt{Q121} & \texttt{Q121} \\
Importance of God & Value & Not at all -- Very important (10) & \texttt{Q164} & \texttt{Q164} \\
Strong leader without parliament or elections & Preference & Very good -- Very bad (4) & \texttt{Q235} & \texttt{Q235} \\
Same-sex couples are as good parents & Value & Agree strongly -- Disagree strongly (5) & \texttt{Q36} & \texttt{Q36} \\
Men make better political leaders & Value & Strongly agree -- Strongly disagree (4) & \texttt{Q29} & \texttt{Q29} \\
\bottomrule
\end{tabular*}

\medskip
\parbox{\textwidth}{\footnotesize $^\dagger$Derived from several survey variables.
$^\ddagger$Canada asked 0--10, grouped into four.
$^\S$Canada: in the past 3 months.
Type: what the question asks about.}
\end{table}

\clearpage
\section{Additional Results}

\begin{figure*}[!ht]
  \centering
  \includegraphics[width=\textwidth]{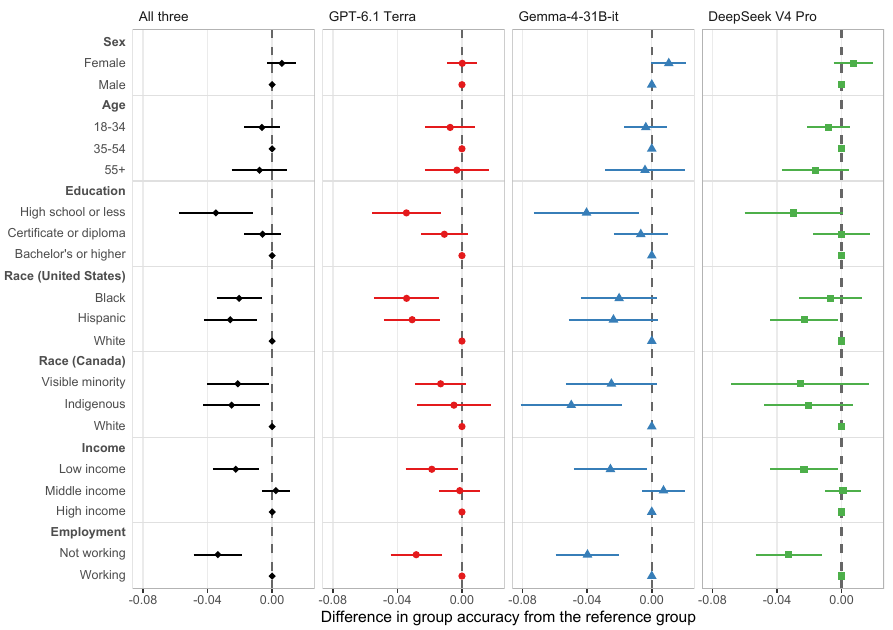}
  \caption{Group accuracy by demographic group, for the three models pooled and
  for each model. OLS regressions of a cell's accuracy (1 $-$ nEMD between the
  survey's and the model's answer distributions) on the cell's groups, with
  fixed effects for each question and model (pooled) or each question (one
  model); each group is compared with its variable's reference group, drawn at
  0. Sex, age, and education: sex $\times$ age $\times$ education cells; race:
  race $\times$ sex $\times$ age $\times$ education cells with 20 or more
  respondents, using each country's own groups; income and employment: cells
  that add the variable, with sex, age, and education controlled. All from the
  prompts that state race, income, and employment. Lines show 95\% confidence
  intervals, with standard errors clustered by question.}
  \Description{Four panels of point estimates with confidence intervals by
  demographic group, with reference groups at zero.}
  \label{fig:accuracy-groups}
\end{figure*}

\end{document}